\documentclass[10pt,twocolumn,letterpaper]{article}

\usepackage[pagenumbers]{cvpr} 

\usepackage{booktabs}
\usepackage{multirow}

\definecolor{cvprblue}{rgb}{0.21,0.49,0.74}
\usepackage[pagebackref,breaklinks,colorlinks,allcolors=cvprblue]{hyperref}

\def\confName{CVPR}
\def\confYear{2027}

\title{Code as DAgger: Teaching Robot Policies to Recover through Agentic Coding}

\author{
    Shunkai Zhou$^{1,*}$ \quad
    Puzhen Yuan$^{2,3,*}$ \quad
    Yanjiang Guo$^{2,3,*}$ \\[4pt]
    Yingdian Cao$^{1}$ \quad
    Jianyu Chen$^{2,3,\dagger}$ \quad
    Hongbin Zha$^{1,4,\dagger}$ \\[8pt]
    \small
    $^{1}$Peking University \quad
    \small
    $^{2}$Robotera \quad
    $^{3}$Tsinghua University \quad
    \small
    $^{4}$Anqing Normal University \\[4pt]
    \small
    $^{*}$Equal contribution \qquad
    $^{\dagger}$Corresponding author
}
\begin{document}
\maketitle
\begin{abstract}

End-to-end robot policies trained on expert demonstrations via imitation learning have achieved great success across wide range of tasks. However, small errors can compound during rollouts, leading policies into out-of-distribution (OOD) states from which they struggle to recover. Dataset Aggregation (DAgger) addresses this problem by collecting expert corrections on states visited by the policy, often with a human in the loop. More recently, generalist agents have been used to provide recovery guidance, but querying them repeatedly during rollouts incurs substantial latency and cost.
We introduce Code as DAgger, a framework that uses reusable code to help robot policies learn recovery behaviors efficiently. For each task, a generalist agent analyzes the task structure and a small set of policy rollouts to identify observed failures and anticipate potential ones. It then synthesizes a single program that introduces perturbations to broaden the range of states the policy encounters, and executes recovery actions. Once generated, the program runs autonomously during subsequent rollouts without further agent calls. This approach automates the collection of targeted recovery data and enables us to train a generalist robot policy that recovers more reliably from failures.
Across six RoboDojo tasks under Clean and Random conditions,
our method improves average task success from 25.7\% to 59.3\%
and recovery success from 23.3\% to 52.0\% compared with
an expert-trained $\pi_{0.5}$.
Project page: \url{https://shunkaizhou.github.io/code-as-dagger/}

\end{abstract}    
\section{Introduction}
\label{sec:introduction}

\begin{figure}[t]
	\centering
	\includegraphics[width=0.98\columnwidth]{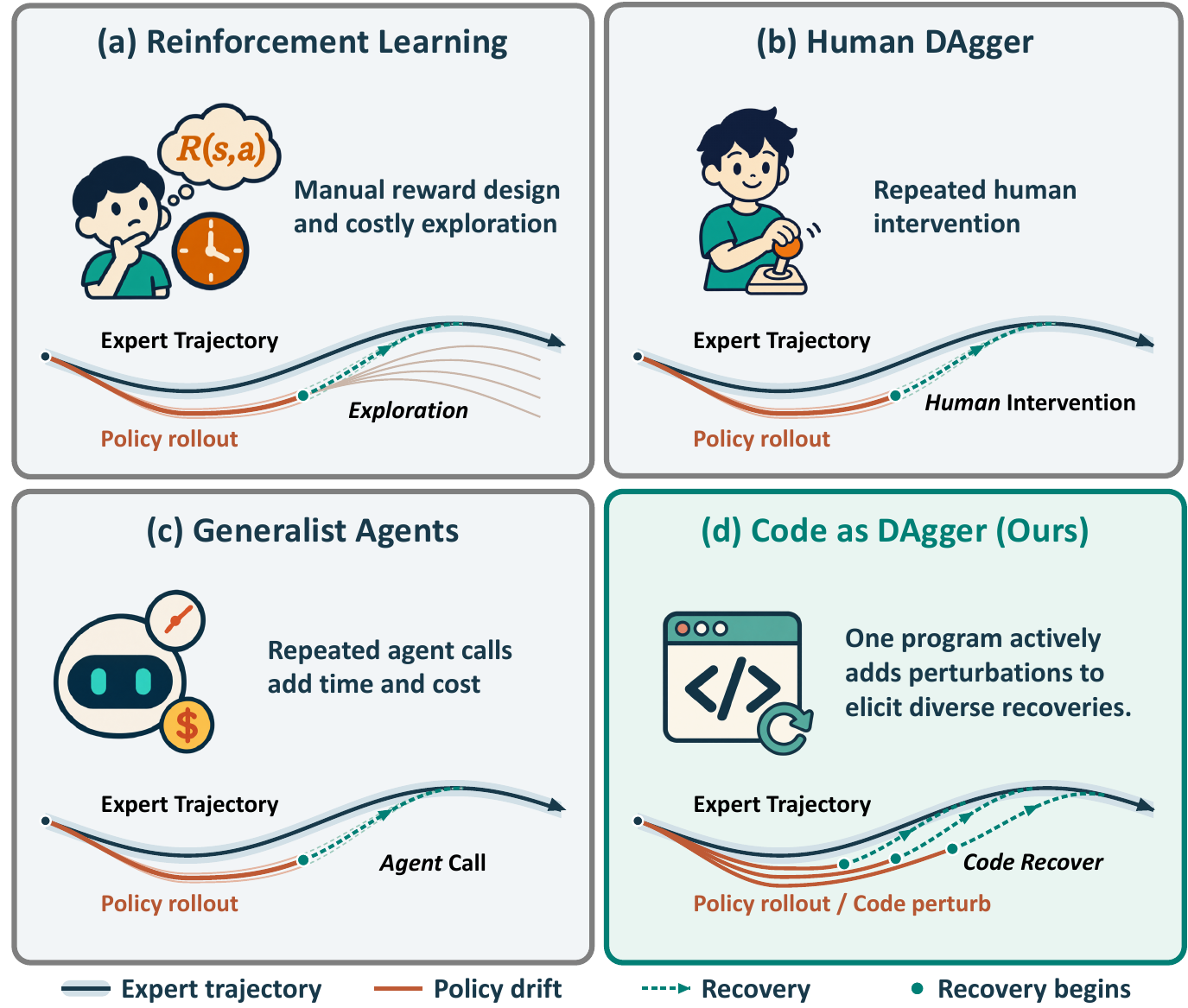}
	\caption{Prior approaches use RL, human-in-the-loop DAgger, or guidance from generalist agents to help robot policies recover from out-of-distribution (OOD) states. Code as DAgger first observe failure patterns in rollout trajectories and then generate reusable program that actively perturbs task execution to generate diverse recovery experience.}
	\label{fig:teasor} 
    \vspace{-4mm}
\end{figure}

End-to-end robot policies trained via imitation learning, including vision-language-action (VLA) models~\cite{kim2024openvla,pi2025pi05,community2026starvla,baai2025robobrainx0,zhang2025hirt,zhang2025upvla,chen2025villax,hu2026bagelvla,guo2026vlaw,huang2026breakinglockin,zhang2026vlm4vla,zhu2026harp,liu2026gala} and world-action models (WAMs)~\cite{li2025uva,ye2026dreamzero,guo2026vpp2,hu2025vpp,guo2024pad,yuan2026egostudy}, have achieved strong performance across a wide range of tasks. Expert demonstrations show these policies how to act in states that experts have visited. During rollout, however, the robot’s own actions determine which states it encounters next. Small action errors can compound over time, steering the robot into states poorly represented in the demonstrations~\cite{ross2011dagger}. Once there, the policy may struggle to resume the task because it has seen few examples of the corrective actions needed. A central challenge is therefore to give robot policies experience recovering from the kinds of errors they make during execution.

Existing approaches obtain recovery experience through interaction
and external guidance.
Online reinforcement learning improves policies through robot
interaction and reward feedback, with recent approaches also
incorporating demonstrations and expert interventions~\cite{pi2025recap,guo2025irevla}.
DAgger provides expert action labels at states visited by the
learner and aggregates them for subsequent policy
updates~\cite{ross2011dagger}.
In human-guided variants such as HG-DAgger, an operator monitors execution and intervenes when a correction is needed~\cite{kelly2019hgdagger}.
Providing interventions across a broad range of learner errors can place a substantial burden on human operators~\cite{hoque2024intervengen}.
More recently, work with GPT-6 Astra has shown that a generalist agent can monitor execution and provide corrective actions~\cite{galbot2026astra}.
Repeated model calls, however, add latency and inference cost to each rollout.

Executable code can consolidate a generalist agent's capabilities into a reusable program that runs without further agent calls, substantially reducing the time and monetary cost of subsequent rollouts.
Code as Policies expresses robot behaviors as model-generated programs~\cite{liang2023codeaspolicies}, while RAX develops reusable programs through interaction and exploration~\cite{huang2026rax}.
However, generated code policies can be task-specific, and a new task may require a new program.
Instead of deploying each program as a stand-alone policy, we use it as a teacher: each program generates recovery trajectories for its task, and a single robot policy learns from those trajectories across tasks.

We introduce \textbf{Code as DAgger}, a framework that uses failures observed in a small set of initial policy rollouts to generate recovery data for imitation learning. Our approach builds on the observation that \textbf{many failures within a task are variations of a few recurring error patterns}. Given task instructions, expert demonstrations, and the initial rollouts, a generalist agent identifies these patterns and writes a program that introduces controlled variations of each error and demonstrates how to recover. For example, if a gripper misses an object because its approach is slightly offset, the program varies the direction and magnitude of the offset and shows how to realign the gripper for a successful grasp. In this way, a single observed failure can yield a family of recovery trajectories without further agent calls or additional rollouts spent waiting for each variation to arise naturally. We combine the generated trajectories with expert demonstrations across tasks to train a single generalist robot policy that learns both task execution and recovery.

We evaluate Code as DAgger on six RoboDojo tasks under Clean
and Random conditions.
Compared with the expert-trained $\pi_{0.5}$ baseline,
Ours$^{+}$ improves average task success by 37.3 and 30.0
percentage points under the two conditions, respectively.
Further experiments demonstrate improved recovery from execution
deviations and successful execution of new task combinations.
Our contributions are:
\begin{itemize}
    \item We introduce Code as DAgger, an agentic coding framework that constructs a reusable code teacher integrating task execution, perturbation generation, and recovery.
    \item We develop a perturbation strategy informed by task structure and policy rollouts, expanding individual failure types into diverse recovery trajectories.
    \item Experiments on six RoboDojo tasks demonstrate the effectiveness of our method and the cost and time benefits of code reuse for recovery data collection.
\end{itemize}

\begin{figure*}[t]
\centering
\includegraphics[width=\linewidth]{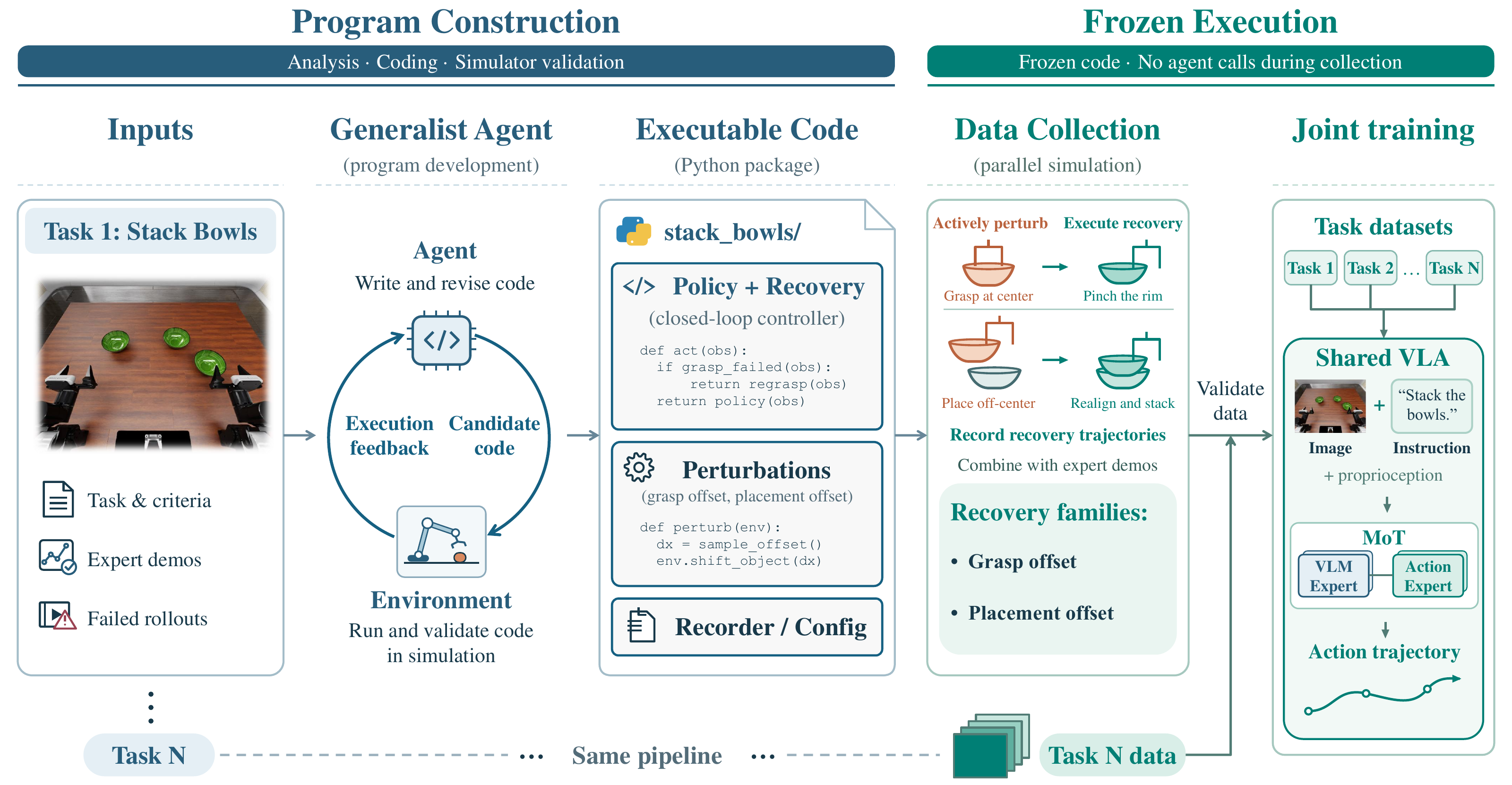}
\caption{\textbf{Overview of Code as DAgger.}
Given task instructions, expert demonstrations, and a small set of failed policy rollouts, a generalist agent analyzes task structure and execution errors to construct a unified program for task execution, parameterized perturbations, and recovery.
The program is refined through interaction with environments.
Once frozen, it varies perturbation parameters to generate diverse recovery trajectories without further agent calls.
These trajectories are combined with expert demonstrations from multiple tasks to train a shared robot policy.}
\label{fig:system_diagram}
\end{figure*}

\section{Related Work}
\label{sec:related_work}

\subsection{Robot Policy Recovery Learning}

Imitation learning trains a robot policy on states visited by an expert, but at deployment the policy’s own actions determine which states it encounters. Even a small action error can steer the robot into a state poorly represented in the demonstrations, where further errors may compound~\cite{ross2011dagger}. Learning to recover therefore requires examples of what to do after execution departs from the demonstrated trajectory. Interactive imitation learning obtains such supervision directly~\cite{hoque2022thriftydagger,cai2025aim}. DAgger~\cite{ross2011dagger} queries an expert for actions in learner-visited states and adds these labels to the training set, while HG-DAgger~\cite{kelly2019hgdagger} lets a human operator take control when a correction is needed. Other approaches learn from a combination of interventions and autonomous experience. HIL-SERL~\cite{luo2025hilserl} uses demonstrations and human interventions alongside a learned reward classifier for reinforcement learning, while RECAP~\cite{pi2025recap} uses advantage conditioning to learn from demonstrations, autonomous rollouts, and expert corrections. Vision-language models can also guide recovery during execution~\cite{si2026fewertokens}. Phoenix~\cite{xia2025phoenix} uses visual feedback to revise the motion instruction given to a diffusion policy, and GPT-6 Astra~\cite{galbot2026astra} can generate numerical actions to correct a learned policy’s execution, though repeated inference incurs substantial latency and token cost. Code as DAgger uses a small set of failed rollouts to identify recurring errors, then generates variations and their corrections in code so that a policy can learn from many recovery examples without requiring a new intervention for each one.

\subsection{Agentic Coding for Robotics}
Generalist agents can interpret robot observations, reason about task progress, and write executable code. These capabilities allow them to support both policy execution and policy learning~\cite{lu2026hitch}. The first category of methods keeps the agent in the loop during execution. At the task level, an agent can select skills that are relevant to the instruction and feasible in the current state~\cite{ichter2023saycan}, detect when execution violates a planned constraint~\cite{guo2024doremi}, or revise a multi-robot plan in response to execution feedback~\cite{yuan2026remac}. Harness VLA~\cite{zhang2026harnessvla} uses past successes and failures to decide when to invoke a frozen VLA for contact-rich manipulation and how to reposition the robot before retrying. Agents can also intervene at the action level by generating low-level commands directly~\cite{galbot2026astra}. Recent work also uses GPT-6 Astra to write and execute Python code that calls robot primitives and checks their outcomes during a rollout~\cite{si2026fewertokens,huang2026learningverifier}. This online guidance allows the robot to respond to unexpected events, but repeated model calls add inference cost to each rollout and can delay corrections.

The second category uses the agent during program development so that the resulting code can guide execution without further agent calls. Code-as-Monitor~\cite{zhou2025codeasmonitor} turns spatial and temporal constraints into executable checks over tracked visual elements. Code as Policies~\cite{liang2023codeaspolicies} composes perception and control routines into robot policies, while COAP~\cite{hu2026embodied} maintains an explicit estimate of task state and uses it to select actions. RAX~\cite{huang2026rax} and ASPIRE~\cite{lu2026aspire} refine control programs through robot interaction and retain useful skills for later tasks. In JustRUA, a Codex agent uses demonstrations to write reusable Python routines for grasping, transporting, placing, and pushing objects~\cite{wang2026justrua}. ENPIRE~\cite{xiao2026enpire} uses feedback from real-world trials to improve both policies and their training code.
However the constructed code often contains some task-specific designs and require reconstruct when facing new tasks.
Code as DAgger uses each task-specific program as a recovery teacher.
By learning from the corrective trajectories these teachers generate,
a single policy conditioned on observations and instructions can
recover across tasks without calling the agent or running the
teacher programs at deployment.

\subsection{Automatic Robot Data Generation}
Demonstration generation methods adapt recorded motions to new object poses and affordances~\cite{mandlekar2023mimicgen,zhang2026affordgen} or synthesize trajectories for manipulation in simulation~\cite{mu2025robotwin,wang2025mobileh2r,deng2025graspvla}.
Recovery data also need to show how a policy can resume a task after an error.
Prior methods induce such states by perturbing expert actions, expand human interventions into corrective trajectories, or use observed failures to guide the collection of reset behaviors~\cite{laskey2017dart,hoque2024intervengen,zhao2026flare}.
Recent systems generate trajectories with agent-written programs or digital twins~\cite{shen2026embodiedswe,liu2026recova}, while others use learner rollouts to identify states that require correction~\cite{wang2026simpt,lang2026embodirsi}.
In Code as DAgger, an agent combines task structure with a small
set of failed learner rollouts to identify recurring error patterns.
It constructs a unified program that varies perturbation
parameters within these patterns and executes the corresponding
recoveries.
Once frozen, the program generates diverse corrective trajectories
by varying the perturbation parameters, without further agent calls
or additional learner rollouts.

\section{Method}
\label{sec:method}

Code as DAgger teaches robot policies to recover from execution errors through agentic coding.
As shown in Fig.~\ref{fig:system_diagram}, a generalist agent uses task demonstrations and failed learner rollouts to develop a reusable code teacher.
The teacher executes tasks, creates parameterized deviations, and performs corrective actions.
Repeated execution of the frozen program under varied perturbation
settings produces recovery trajectories for training a shared policy
across tasks.
\subsection{Problem Setup and Motivation}
\label{sec:problem_formulation}

Let $s_t$ denote the environment state and
$x_t=(o_t,p_t,g)$ the policy input, consisting of visual observations,
robot proprioception, and a task instruction.
We seek to train a policy $\pi_\theta$ that completes tasks and corrects
deviations encountered during execution.

Following the cost-to-go analysis of DAgger~\cite{ross2011dagger},
we examine how action errors at learner-visited states affect task performance.
Let $J(\pi)$ denote the expected cumulative cost over a horizon of $T$ steps,
with per-step costs bounded in $[0,1]$.
For a corrective teacher $\pi_C$, let $V_t^{\pi_C}(s)$ be the expected
remaining cost of following the teacher from state $s$, and
$Q_t^{\pi_C}(s,\pi)$ the corresponding cost of first taking an action
from $\pi$ and then following the teacher.
Define
\begin{equation}
    \ell_t(s,\pi)
    =
    \frac{
    \left[
    Q_t^{\pi_C}(s,\pi)-V_t^{\pi_C}(s)
    \right]_{+}
    }{u},
    \label{eq:corrective_error}
\end{equation}
where $[z]_{+}=\max(z,0)$ and $u>0$ bounds the positive excess
cost of a single action.
Thus, $\ell_t\in[0,1]$ measures the consequence of an action error.
A telescoping cost decomposition gives
\begin{equation}
\begin{aligned}
    J(\pi)-J(\pi_C)
    &\le uT\,\epsilon_{\pi},\\
    \epsilon_{\pi}
    &=
    \frac{1}{T}\sum_{t=1}^{T}
    \mathbb{E}_{s\sim d_{\pi}^{t}}
    \left[\ell_t(s,\pi)\right],
\end{aligned}
    \label{eq:execution_error}
\end{equation}
where $d_{\pi}^{t}$ is the state distribution induced by the learner
at step $t$.

Partitioning learner-visited states into nominal and deviated states yields
\begin{equation}
    \epsilon_{\pi}
    =
    (1-\rho)\epsilon_{\mathrm{nom}}
    +
    \rho\epsilon_{\mathrm{dev}},
    \label{eq:error_decomposition}
\end{equation}
where $\rho$ is the expected fraction of execution spent in deviated
states, and the two error terms are the corresponding conditional
averages of $\ell_t$.
Successful demonstrations provide action supervision primarily for
nominal execution.
When deviated states are poorly represented, collecting more trajectories
of the same kind can leave their corrective actions insufficiently supervised.
Recovery trajectories extend supervision to these states.
Our method uses task structure and observed learner failures to determine
which deviations to generate and which corrective behaviors to demonstrate.

\subsection{Failure-Guided Program Construction}
\label{sec:program_synthesis}

For each task, the agent receives the task instruction, example expert
demonstrations, and ten failed rollout videos from a $\pi_{0.5}$ policy
fine-tuned on the expert demonstrations.
It examines the task sequence and failed executions to identify observed
errors and anticipate other plausible deviations.
For each failure mode, the agent specifies the relevant execution stage,
the object or robot state to perturb, the parameters controlling the
perturbation, and the behavior needed to resume the task.

The agent develops a unified program containing task-execution,
perturbation, and recovery routines.
The agent and generated program access object geometry and poses,
robot states, contact information through detection and grounding modules.
The program specifies when perturbations and corrective execution occur;
the corrective actions are computed from the current scene state and
remaining task requirements.

The agent tests and revises the program using execution traces and
simulator feedback.
Validation covers nominal execution with perturbations disabled and
recovery from perturbed scenarios.
We freeze the program once both nominal task success and recovery
success reach at least $95\%$.
The frozen program is then reused for trajectory collection.

\subsection{Recovery Trajectory Generation}
\label{sec:data_generation}

\paragraph{Parameterized deviations.}
Each failure mode $m$ is associated with eligible execution stages
and perturbation parameters $\boldsymbol{\xi}$.
At a selected stage $\tau$, the program applies
\begin{equation}
    s_{\tau}^{+}
    =
    \mathcal{I}_{m}
    \left(s_{\tau}^{-};\boldsymbol{\xi}\right),
    \label{eq:perturbation}
\end{equation}
where $s_{\tau}^{-}$ and $s_{\tau}^{+}$ denote the states immediately
before and after the intervention.
Perturbations modify object poses or robot configurations.
Their parameters control quantities such as translation direction,
displacement magnitude, and orientation offset.
Varying these parameters expands an identified error into a family
of related recovery scenarios.
Each episode contains a single perturbation.

We consider two correction timings.
\emph{Early correction} addresses a deviation before the intended
interaction fails, such as correcting an offset approach before
a missed grasp.
\emph{Post-failure recovery} begins after the interaction has failed
and restores progress from the resulting state.
The task program specifies any execution or settling interval between
the perturbation and the start of correction.

In Stack Bowls, observed grasp instability, slippage, and placement errors guide the agent's perturbation design. Before a selected grasp or placement descent, the program horizontally translates the target bowl or the supporting bowl or stack, respectively, once per episode. Displacement magnitude and direction are sampled uniformly from 3--10\,cm and $0^\circ$--$360^\circ$. Candidates are filtered for table boundaries, visibility, and collisions using a 1\,cm clearance. Varying the operation and sampled offsets expands each error pattern into a family of recovery scenarios under both Clean and Random conditions. After holding its pose for two seconds, the robot recovers using updated bowl poses, stacking relationships, and arm and gripper states. It realigns with the bowl rim before grasping, or moves the held bowl above the updated stack before lowering and releasing it. The program then completes stacking and returns both arms to their initial poses.

\paragraph{Collection and filtering.}
We sample scene configurations and perturbation parameters and execute
the frozen program in parallel.
Recording begins from a synchronized observation after the perturbation
and its prescribed waiting interval.
Each trajectory records visual observations, measured proprioception,
the task instruction, and executed actions from corrective execution
through task completion.
The injected state transition and the preceding execution are excluded.

We retain only trajectories that satisfy the full task-completion
conditions, including any required terminal robot configuration.
Observation--action alignment is checked, and scene and perturbation
metadata are retained for traceability.
Once the program is frozen, subsequent collection uses code execution
and simulation without further generalist-agent calls or additional
learner rollouts.

\subsection{Policy Training with Recovery Trajectories}
\label{sec:policy_training}

We train a shared, instruction-conditioned policy across $K=6$
tasks under Clean and Random conditions.
Let $\mathcal{D}_{k,c}^{r}$ denote the training data for task $k$,
scene condition $c\in\mathcal{C}=\{\mathrm{Clean},\mathrm{Random}\}$,
and source $r\in\{\mathrm{exp},\mathrm{rec}\}$, corresponding to
expert demonstrations and code-generated recovery trajectories.
We uniformly sample a task, a scene condition, and a data source,
then sample an action-chunk start uniformly from the retained
frames in the selected group.
This gives the 24 task--condition--source groups equal sampling
probability, independently of their dataset sizes.
For recovery data, sampling covers the entire recorded segment
from the start of corrective execution through task completion.
The training objective is
\begin{equation}
\begin{aligned}
\mathcal{L}(\theta)
&= \frac{1}{4K}
\sum_{k=1}^{K}
\sum_{c\in\mathcal{C}}
\sum_{r\in\{\mathrm{exp},\mathrm{rec}\}} \\
&\qquad
\mathbb{E}_{(x,A)\sim\mathcal{D}_{k,c}^{r}}
\left[L_{\mathrm{IL}}(\theta;x,A)\right],
\end{aligned}
\label{eq:policy_training}
\end{equation}
where $A$ is the action chunk associated with input $x$.

We initialize the policy from the released $\pi_{0.5}$ base
checkpoint~\cite{pi2025pi05} and optimize its conditional
flow-matching objective for $L_{\mathrm{IL}}$ using OpenPI.
The policy is conditioned on a high-mounted external-camera
image, left- and right-wrist-camera images, measured
proprioception, and the task instruction.
It predicts a 50-step action chunk and executes the first
20 steps before acquiring a new observation and replanning.
At deployment, the same policy performs both task execution
and error recovery from these inputs.

\paragraph{Implementation details.}
For each arm, translation targets are Cartesian offsets from
the measured end-effector position at the chunk start, and
rotation targets are relative quaternions.
All targets in a chunk share the same observed reference pose,
while gripper commands remain absolute.
Quaternion signs are made temporally continuous before
computing relative rotations.
We recompute normalization statistics separately for the
expert-only and recovery-augmented datasets, using all frames
and the complete 50-step action targets.

All training runs use a batch size of 384.
The $\pi_{0.5}$ baseline, Ours$_{\mathrm{dur}}$, and Ours are
fine-tuned for 20,000 updates.
Ours$^{+}$ continues training on the same corpus as Ours
to 60,000 updates.
All variants use AdamW with
$(\beta_1,\beta_2)=(0.9,0.95)$, $\epsilon=10^{-8}$,
and weight decay $10^{-10}$.
The learning rate warms up over 500 updates to
$2.5\times10^{-5}$, follows cosine decay to
$2.5\times10^{-6}$ at update 10,000, and remains constant
for the rest of training.
We clip the global gradient norm at 1.0 and maintain an
exponential moving average of the model parameters
with decay 0.99.
\begin{table*}[t]
\centering
\caption{\textbf{Task performance and recovery-data effectiveness
on six RoboDojo tasks.}
We report Score and success rate (SR, \%) over 25 episodes per task
and condition; higher is better.
Avg. is the unweighted mean across all 12 task--condition combinations.
For each metric, the best result in each column is bolded, including ties.
Ours$_{\mathrm{dur}}$ replaces half of the expert demonstrations
with recovery trajectories of equal total recorded duration.
Ours and Ours$^{+}$ use the full recovery-augmented training corpus.}
\label{tab:robodojo_generalization}
\begingroup
\small
\setlength{\tabcolsep}{1.5pt}
\renewcommand{\arraystretch}{1.10}

\begin{tabular*}{\textwidth}
{@{\extracolsep{\fill}}lcl*{13}{c}@{}}
\toprule
\multirow{2}{*}{\textbf{Method}}
& \multirow{2}{*}{\textbf{Updates}}
& \multirow{2}{*}{\textbf{Metric}}
& \multicolumn{2}{c}{\shortstack{Pour liquid\\into cup}}
& \multicolumn{2}{c}{\shortstack{Stack\\blocks}}
& \multicolumn{2}{c}{Push T}
& \multicolumn{2}{c}{\shortstack{Stack\\bowls}}
& \multicolumn{2}{c}{\shortstack{Sort nesting\\dolls by size}}
& \multicolumn{2}{c}{\shortstack{Make\\toast}}
& \multirow{2}{*}{Avg.} \\
\cmidrule(lr){4-5}
\cmidrule(lr){6-7}
\cmidrule(lr){8-9}
\cmidrule(lr){10-11}
\cmidrule(lr){12-13}
\cmidrule(lr){14-15}
& & & Clean & Random & Clean & Random & Clean & Random
& Clean & Random & Clean & Random & Clean & Random & \\
\midrule

\multirow{2}{*}{$\pi_{0.5}$}
& \multirow{2}{*}{20k}
& Score
& 28.0 & 40.0
& 39.2 & 18.0
& 12.0 & 4.0
& 86.4 & 89.8
& 8.0 & 0.0
& 7.0 & 9.0
& 28.5 \\
& & SR
& 28.0 & 40.0
& 32.0 & 12.0
& 12.0 & 4.0
& 84.0 & 88.0
& 8.0 & 0.0
& 0.0 & 0.0
& 25.7 \\

\midrule

\multirow{2}{*}{Ours$_{\mathrm{dur}}$}
& \multirow{2}{*}{20k}
& Score
& 32.0 & 40.0
& 78.4 & 62.0
& 12.0 & 0.0
& \textbf{93.2} & \textbf{96.0}
& 0.0 & 0.0
& 10.0 & 10.0
& 36.1 \\
& & SR
& 32.0 & 40.0
& 76.0 & 56.0
& 12.0 & 0.0
& \textbf{92.0} & \textbf{96.0}
& 0.0 & 0.0
& 4.0 & 0.0
& 34.0 \\

\addlinespace[3pt]

\multirow{2}{*}{\textbf{Ours}}
& \multirow{2}{*}{20k}
& Score
& 64.0 & 64.0
& 81.8 & \textbf{83.0}
& 24.0 & \textbf{28.0}
& 89.8 & 89.2
& 60.0 & 16.0
& \textbf{26.0} & \textbf{23.0}
& 54.1 \\
& & SR
& 64.0 & 64.0
& 80.0 & \textbf{80.0}
& 24.0 & \textbf{28.0}
& 88.0 & 88.0
& 60.0 & 16.0
& \textbf{16.0} & \textbf{8.0}
& 51.3 \\

\addlinespace[3pt]

\multirow{2}{*}{\textbf{Ours}$^{+}$}
& \multirow{2}{*}{60k}
& Score
& \textbf{68.0} & \textbf{80.0}
& \textbf{96.6} & 82.4
& \textbf{48.0} & 20.0
& \textbf{93.2} & 93.2
& \textbf{68.0} & \textbf{44.0}
& \textbf{26.0} & \textbf{23.0}
& \textbf{61.9} \\
& & SR
& \textbf{68.0} & \textbf{80.0}
& \textbf{96.0} & \textbf{80.0}
& \textbf{48.0} & 20.0
& \textbf{92.0} & 92.0
& \textbf{68.0} & \textbf{44.0}
& \textbf{16.0} & \textbf{8.0}
& \textbf{59.3} \\
\bottomrule
\end{tabular*}

\par\vspace{4pt}
\begin{minipage}{\textwidth}
\footnotesize
\textit{Budgets.}
Ours$_{\mathrm{dur}}$ matches both the total recorded trajectory
duration and the number of updates of $\pi_{0.5}$.
Ours matches the update budget while using additional recovery
trajectories.
Ours$^{+}$ uses the same corpus as Ours with
$U_{+}=60{,}000$ updates.
\end{minipage}
\endgroup
\end{table*}

\section{Experiments}
\label{sec:experiments}

We evaluate Code as DAgger on six RoboDojo tasks under Clean
and Random conditions and two physical manipulation tasks.
The experiments examine task performance, the value of recovery
trajectories, corrective behavior, task generalization,
collection efficiency, and the benefit of simulated recovery
trajectories for real-world policy learning.

\subsection{Simulation Setup}
\label{sec:exp_setup}

\begin{figure}[t]
\centering
\includegraphics[width=\linewidth]{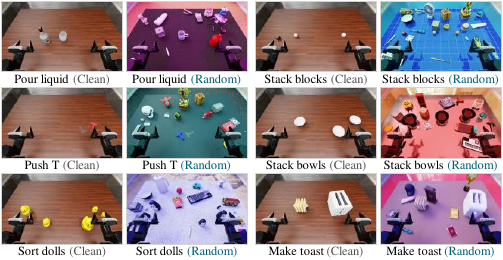}
\caption{\textbf{RoboDojo evaluation scenarios.}
Initial states of the six tasks under Clean and Random conditions.}
\label{fig:robodojo_setup}
\end{figure}

Our simulation evaluation includes six tasks:
Pour Liquid into Cup, Stack Blocks, Push T, Stack Bowls,
Sort Nesting Dolls by Size, and Make Toast.
Figure~\ref{fig:robodojo_setup} shows their initial configurations.
All methods train a shared policy across the six tasks.
The $\pi_{0.5}$ baseline uses 100 expert trajectories per task
and condition.
Ours and Ours$^{+}$ retain these demonstrations and add 1,000
code-generated recovery trajectories per task and condition,
giving 200 expert and 2,000 recovery trajectories per task.
Training details follow Sec.~\ref{sec:policy_training}.

We use the standard and randomized task configurations of
RoboDojo~\cite{chen2026robodojo}, denoted Clean and Random.
Clean uses the standard scene appearance, while Random introduces
variations in background, surface materials, lighting, and
tabletop distractors.
Evaluation uses the predefined layouts associated with seed 2,
with 25 episodes per task and condition, yielding 300 evaluations
per policy.
All methods use the same layouts and execution horizon.
We report the mean benchmark Score on a 0--100 scale, which
credits partial task progress, and success rate (SR, \%),
which measures full task completion.
Success follows the benchmark criteria, including terminal robot
configurations where required.
Overall averages assign equal weight to the 12 task--condition
combinations.

\subsection{Task Performance and Data Effectiveness}
\label{sec:main_results}

\paragraph{Performance at convergence.}
Table~\ref{tab:robodojo_generalization} compares the expert-trained
baseline and our recovery-trained policies.
The baseline converges at approximately 20,000 updates, whereas
Ours$^{+}$ converges at 60,000; extending baseline training to
60,000 updates leads to no change in performance.
Ours$^{+}$ increases average SR from 25.7\% to 59.3\% and average
Score from 28.5 to 61.9.
SR improves across all 12 task--condition combinations.
For Stack Blocks, it rises from 32.0\% to 96.0\% under Clean
and from 12.0\% to 80.0\% under Random.
The gains extend to tasks with low baseline success, including
Sort Nesting Dolls by Size, which improves from 8.0\% to 68.0\%
under Clean and from 0.0\% to 44.0\% under Random.
Make Toast remains challenging, with SRs of 16.0\% and 8.0\%.

\paragraph{Equal training budget.}
We additionally evaluate Ours at 20,000 updates to match the
baseline's training budget.
Average SR increases from 25.7\% to 51.3\%, with improvements
under both Clean and Random conditions.
Recovery trajectories therefore benefit policy learning even
at the same number of updates.
Continuing training on the same corpus yields a further
8.0-percentage-point increase in average SR.
The effect of additional training varies across tasks:
Push T improves from 24.0\% to 48.0\% under Clean,
while its Random performance decreases from 28.0\% to 20.0\%.

\paragraph{Equal trajectory duration.}
Ours$_{\mathrm{dur}}$ replaces half of the expert demonstrations
within each task--condition pair with recovery trajectories
of equal total recorded duration.
It preserves the overall trajectory duration and uses the same
20,000 updates as the baseline.
Average SR increases from 25.7\% to 34.0\%.
The clearest gains occur in stacking: Stack Blocks improves
from 32.0\% to 76.0\% under Clean and from 12.0\% to 56.0\%
under Random, while Stack Bowls gains 8.0 percentage points
under both conditions.
Push T and Sort Nesting Dolls by Size show no consistent benefit
under this replacement budget.
These results support the value of corrective experience at a
fixed trajectory-duration budget, with benefits that vary by task.

\begin{table*}[t]
\centering
\caption{\textbf{Recovery from stage-specific execution deviations.}
We report recovery success rate (RSR, \%) over 25 perturbed states
per task and condition.
New states and perturbation parameters are sampled from the
agent-designed error types using the seed-2 configurations.
Both policies start from the same states and must complete the task
within the same execution budget.
Avg. is the unweighted mean across all 12 task--condition combinations.
Higher is better; the best results in each column are bolded,
including ties.}
\label{tab:recovery_evaluation}
\begingroup
\small
\setlength{\tabcolsep}{2pt}
\renewcommand{\arraystretch}{1.12}

\begin{tabular*}{\textwidth}
{@{\extracolsep{\fill}}l*{13}{c}@{}}
\toprule
\multirow{2}{*}{\textbf{Method}}
& \multicolumn{2}{c}{\shortstack{Pour liquid\\into cup}}
& \multicolumn{2}{c}{\shortstack{Stack\\blocks}}
& \multicolumn{2}{c}{Push T}
& \multicolumn{2}{c}{\shortstack{Stack\\bowls}}
& \multicolumn{2}{c}{\shortstack{Sort nesting\\dolls by size}}
& \multicolumn{2}{c}{\shortstack{Make\\toast}}
& \multirow{2}{*}{Avg.} \\
\cmidrule(lr){2-3}
\cmidrule(lr){4-5}
\cmidrule(lr){6-7}
\cmidrule(lr){8-9}
\cmidrule(lr){10-11}
\cmidrule(lr){12-13}
& Clean & Random & Clean & Random & Clean & Random
& Clean & Random & Clean & Random & Clean & Random & \\
\midrule

$\pi_{0.5}$
& 12.0 & 4.0
& 16.0 & 4.0
& 20.0 & 12.0
& 64.0 & \textbf{76.0}
& 32.0 & 16.0
& 4.0 & 20.0
& 23.3 \\

\addlinespace[2pt]

\textbf{Ours}$^{+}$
& \textbf{72.0} & \textbf{48.0}
& \textbf{76.0} & \textbf{68.0}
& \textbf{24.0} & \textbf{16.0}
& \textbf{76.0} & \textbf{76.0}
& \textbf{72.0} & \textbf{44.0}
& \textbf{24.0} & \textbf{28.0}
& \textbf{52.0} \\
\bottomrule
\end{tabular*}
\endgroup
\end{table*}

\begin{figure*}[t]
\centering
\includegraphics[width=\linewidth]{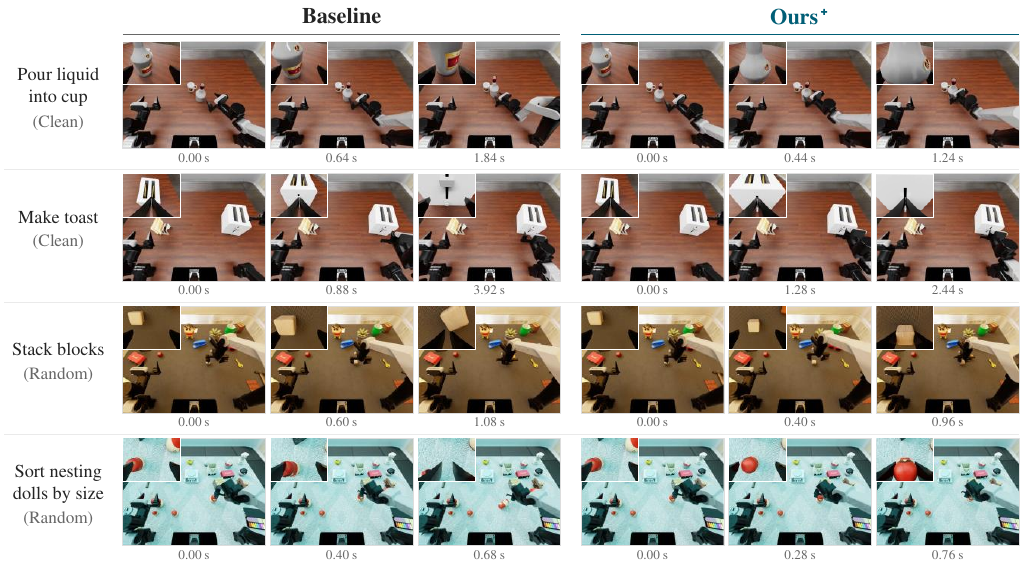}
\caption{\textbf{Qualitative comparison of recovery behavior.}
The $\pi_{0.5}$ baseline and Ours$^{+}$ start from matched
perturbed states under Clean and Random conditions.
Each row presents one task, with temporally ordered frames
for the baseline on the left and Ours$^{+}$ on the right.
The examples show the policies' responses to misaligned
approaches to the bottle, toaster button, block, and nesting doll.
Main images provide a third-person overview from the High camera,
while upper-left insets show synchronized right-wrist camera views,
highlighting the local spatial relationship between the gripper
and the target.
Timestamps denote elapsed time from the start of recovery execution
and are reported independently for each policy.}
\label{fig:qualitative_recovery}
\end{figure*}

\begin{figure*}[t]
\centering
\includegraphics[width=\linewidth]{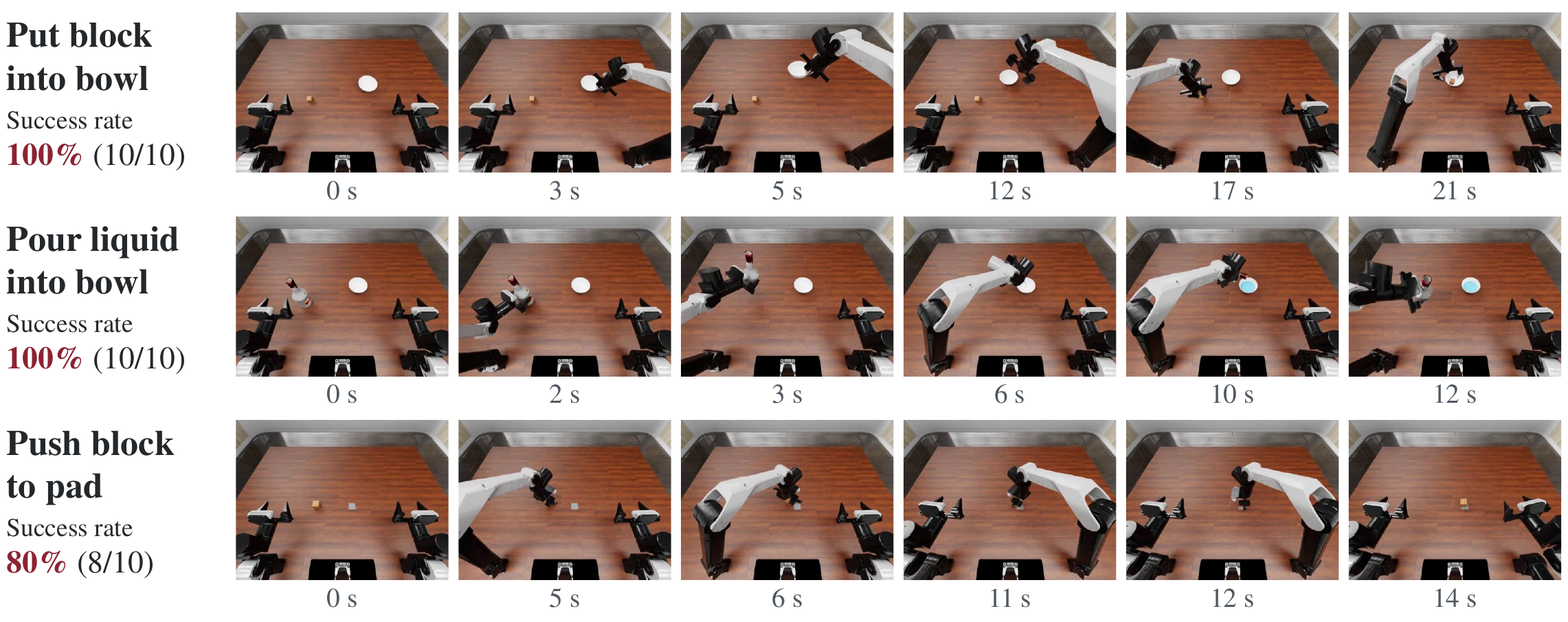}
\caption{\textbf{Generalization beyond the fine-tuning tasks.}
Example executions of Ours$^{+}$ on three tasks excluded from the
six-task fine-tuning corpus.
Without further fine-tuning, the policy succeeds in 10/10 rollouts
on Put Block into Bowl, 10/10 on Pour Liquid into Bowl, and 8/10
on Push Block to Pad.
Timestamps indicate elapsed time in the illustrated executions.}
\label{fig:cross_task_generalization}
\end{figure*}
\subsection{Recovery from Execution Deviations}
\label{sec:recovery_results}

\paragraph{Evaluation protocol.}
We evaluate recovery from new states and parameters sampled
from the agent-designed perturbation types used during collection.
Starting from the seed-2 configurations, we perturb object poses
or robot states at selected execution stages.
Each task--condition pair contains 25 test states, yielding
300 recovery trials per policy.
We compare the converged $\pi_{0.5}$ baseline and Ours$^{+}$
from identical states with the same execution budget.
Recovery success rate (RSR, \%) measures the fraction of trials
that complete the full task from the perturbed state.
Both policies execute directly from their sensor inputs and
task instructions.
\vspace{-4mm}
\paragraph{Recovery performance.}
As shown in Table~\ref{tab:recovery_evaluation}, average SR
increases from 23.3\% to 52.0\%.
The improvement holds under both conditions:
24.7\% to 57.3\% under Clean and 22.0\% to 46.7\% under Random.
The largest gain occurs in Stack Blocks under Random,
where success rises from 4.0\% to 68.0\%.
Pour Liquid into Cup also improves substantially, from 12.0\%
to 72.0\% under Clean and from 4.0\% to 48.0\% under Random.
Recovery remains more difficult for Push T and Make Toast,
whose RSRs range from 16.0\% to 28.0\% with Ours$^{+}$.
The results show improved task completion after execution
has already deviated, alongside the gains in standard evaluation.
\vspace{-4mm}
\paragraph{Qualitative behavior.}
\label{sec:qualitative}
Figure~\ref{fig:qualitative_recovery} shows responses to matched
initial deviations.
In Pour Liquid into Cup, Stack Blocks, and Sort Nesting Dolls
by Size, the gripper begins misaligned with the target object.
Ours$^{+}$ adjusts its approach to bring the target within the grasp.
In the nesting-doll example, the baseline displaces the target
further during its attempted grasp, whereas Ours$^{+}$ realigns
the gripper with the object.
The Make Toast example starts with an offset approach to the
button; Ours$^{+}$ redirects the end effector toward the button.
These sequences illustrate how the learned policy adjusts
gripper--target alignment as execution deviates.

\subsection{Collection Efficiency}
\label{sec:collection_cost}

\paragraph{Measured costs.}
We compare collection through frozen code with direct
agent-driven rollouts.
Both program construction and direct execution use Codex with
GPT-6 Astra at the xhigh reasoning setting.
Program construction requires approximately \$1,000--\$3,000
in agent API charges and 5--15 hours per task.
Direct agent execution incurs approximately \$20 in API charges
and takes 20 minutes per rollout.
Once frozen, the program generates each rollout in approximately
one minute through code execution and simulation, without
further agent calls.

\paragraph{Benefits of reuse.}
The one-time construction expense corresponds to the API charges
of roughly 50--150 direct-agent rollouts.
Reusing the program across subsequent collection spreads this
initial expense over more trajectories, while each additional
rollout requires only code execution and simulation.
This amortization makes repeated recovery collection increasingly
economical, together with the shorter execution time per rollout.

\subsection{Generalization beyond the Fine-Tuning Tasks}
\label{sec:cross_task}

We test generalization beyond the tasks supported by the code
teachers to assess the benefit of training a shared VLA.
We evaluate Ours$^{+}$ on three tasks excluded from the six-task
fine-tuning corpus: Put Block into Bowl, Pour Liquid into Bowl,
and Push Block to Pad.
The same policy receives the corresponding instructions and
runs for ten episodes per task without further fine-tuning.
As shown in Fig.~\ref{fig:cross_task_generalization}, it succeeds
in 10/10, 10/10, and 8/10 trials, respectively,
completing 28 of 30 trials overall.

These tasks combine familiar operations and object roles in
new ways.
The bowl serves as a container for block placement and pouring,
while pushing is applied to a block with a pad as the goal.
The shared policy executes these combinations through the same
observation and action interface, without constructing additional
task programs.
This provides task-level reuse beyond the original collection
programs and illustrates a benefit of learning an
instruction-conditioned policy from their trajectories.

\begin{figure}[t]
\centering
\includegraphics[width=\linewidth]{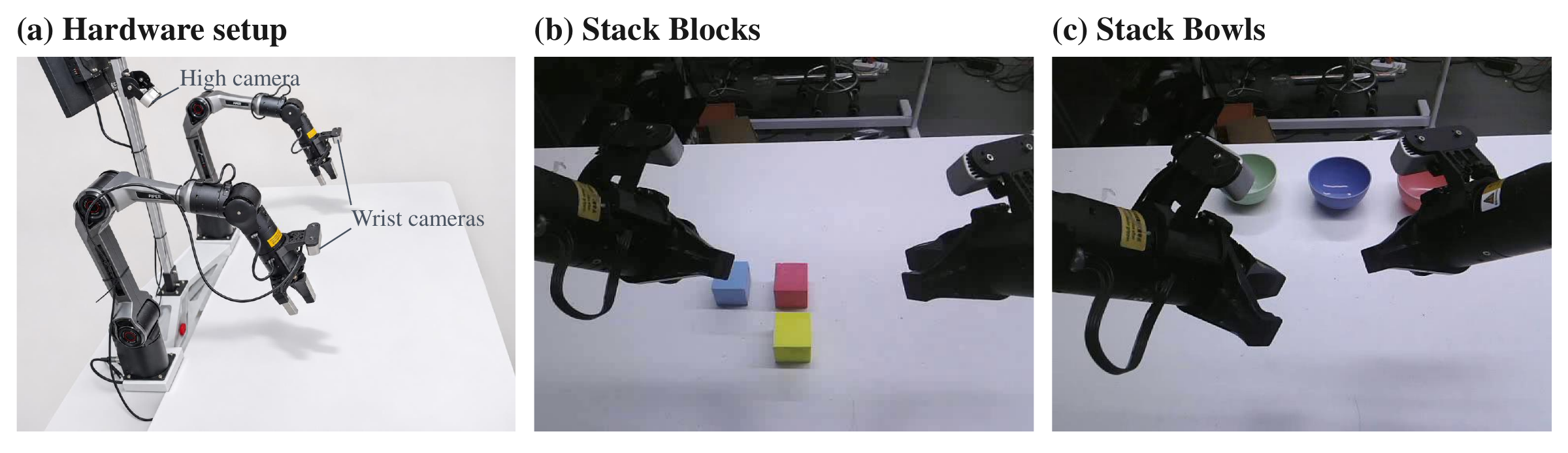}
\caption{\textbf{Real-world evaluation setup.}
(a) Dual-arm platform with a high-view camera and two
wrist cameras.
(b--c) High-view images of Stack Blocks and Stack Bowls,
respectively.}
\label{fig:supp_real_setup}
\end{figure}

\subsection{Real-World Evaluation}
\label{sec:real_world}

\paragraph{Setup.}
We evaluate whether recovery trajectories generated in simulation
also benefit policy learning on physical robots.
The evaluation includes Stack Blocks and Stack Bowls on a
dual-arm AgileX Piper system, with six joints and a gripper
per arm.
One high-view camera and two wrist cameras provide RGB images
at $640 \times 480$ resolution and approximately 30 frames
per second.
Figure~\ref{fig:supp_real_setup} shows the hardware configuration
and the two tasks.

\paragraph{Training data.}
Both methods use the same 100 real-world expert demonstrations
per task.
The baseline is trained exclusively on these demonstrations,
whereas Ours additionally uses 1,000 code-generated recovery
trajectories per task from simulation.
Each method trains a single shared policy jointly on both tasks.

\paragraph{Evaluation.}
Both methods execute action chunks of 20 steps.
We conduct 25 rollouts per method on each task, varying
the initial scene layout across trials.
For each layout, the two policies are evaluated sequentially,
with the scene reset to the same initial object positions
before each rollout.
We report task success rates over these matched trials.

\paragraph{Results.}
As shown in Table~\ref{tab:supp_real_world}, adding simulated
recovery trajectories improves SR from 44\% to 64\% on
Stack Blocks and from 60\% to 76\% on Stack Bowls.
Average SR increases from 52\% to 70\%, a gain of
18 percentage points.
These results show that code-generated recovery trajectories
can complement real-world demonstrations and improve
the physical-task performance of a shared policy.

\begin{table}[t]
\centering
\caption{\textbf{Real-world task performance.}
Both methods train a shared policy on the two tasks using
100 real-world demonstrations per task.
Ours additionally uses 1,000 simulated recovery trajectories
per task.
Success rates (\%) are measured over 25 rollouts per task
with matched initial layouts.
Avg. is the mean across the two tasks.}
\label{tab:supp_real_world}
\begingroup
\small
\setlength{\tabcolsep}{3pt}
\renewcommand{\arraystretch}{1.12}
\begin{tabular*}{\columnwidth}
{@{\extracolsep{\fill}}lccc@{}}
\toprule
Method
& \shortstack{Stack\\blocks}
& \shortstack{Stack\\bowls}
& Avg. \\
\midrule
Baseline (real only)
& 44.0 & 60.0 & 52.0 \\
Ours (real + sim.)
& \textbf{64.0} & \textbf{76.0} & \textbf{70.0} \\
\bottomrule
\end{tabular*}
\endgroup
\end{table}

\section{Conclusion and Limitaion}
\label{sec:conclusion}

We presented Code as DAgger, a framework that turns task structure
and a small set of learner failures into reusable programs for
perturbation and recovery.
Across a set of RoboDojo tasks we evaluated, the resulting shared policy improves
average task success from 25.7\% to 59.3\% and recovery success
from 23.3\% to 52.0\%.
The frozen programs generate further recovery trajectories without
repeated agent calls, while the trained policy also executes new
combinations of familiar skills under additional task instructions.

Despite these success, two limitations remain. First, although a frozen program can generate recovery trajectories without further agent calls, constructing it still requires substantial time and tokens. Reusing validated routines across tasks that share manipulation skills could reduce this upfront cost. Second, extending the pipeline to physical robots requires reliable scene resets, and manual resets can still take a lot time. 
Future work could also use simulation tasks reconstructed from real-world demonstrations~\cite{wang2026rpg}, to generate recovery trajectories at scale with our pipeline.

{
    \small
    \bibliographystyle{ieeenat_fullname}
    \bibliography{main}
}

\end{document}